\documentclass[11pt,a4paper]{article}
\usepackage[T1]{fontenc}
\usepackage{lmodern,microtype,booktabs,amsmath}
\usepackage[margin=25mm,top=22mm,bottom=23mm]{geometry}
\usepackage{xcolor,tikz}
\definecolor{ink}{HTML}{154C5B}
\usepackage[colorlinks=true,linkcolor=ink,citecolor=ink,urlcolor=ink]{hyperref}
\hypersetup{pdftitle={What do elite plans tell us? Matched controls for visual world-model planning},pdfauthor={Alexandre Cassimiro Andreani}}
\usepackage[font=small,labelfont=bf]{caption}
\begin{document}
\begin{center}
{\Large\bfseries What do elite plans tell us?}\\[4pt]
{\Large\bfseries Matched controls for visual world-model planning}
\par\medskip
Alexandre Cassimiro Andreani\\[2pt]
{\small Instituto Federal de Educa\c{c}\~ao, Ci\^encia e Tecnologia de S\~ao Paulo (IFSP), Brazil}
\end{center}
\begin{abstract}
A visual planner keeps the action sequences with the lowest predicted cost for its next round of search. Does learning to rank plans on opposite sides of that cutoff help an agent reach its goal? In Wall, we tested whether the agent could navigate when a doorway moved (adaptation) and still solve tasks with the doorway in its original position (retention). In a pilot, ranking across the cutoff (frontier ranking) solved eight more adaptation tasks than uniform ranking and one more than multistep regression alone. We then tested 64 new tasks, 32 per layout. Regression solved more adaptation tasks under all five matched training schedules: mean success was 66.9\% for regression and 45.6\% for frontier ranking. The mean paired difference (frontier ranking minus regression) was $-21.25$ percentage points (95\% bootstrap interval: $-35.63$ to $-8.75$). On the original layout, frontier ranking missed four or five tasks per schedule that the frozen model had solved, exceeding the prespecified limit of two. In a separate Push-T development study, we gave extra search rounds to the task whose retained plans differed more in their proposed actions. At the same total budget, that rule solved 20 of 24 tasks, compared with 22 for equal allocation and 21 for a lottery.
\end{abstract}

\section{Introduction}
In the Wall simulator, an agent must reach a goal in an arena divided by a wall with a doorway. The planner scores 300 candidate action sequences and keeps the ten with the lowest predicted cost, its \emph{elite} plans. If the plans ranked tenth and eleventh trade places, the next search round draws on a different set. If the eleventh and twelfth trade places, the set stays the same. That difference motivates frontier ranking: train the predictor to order pairs of plans on opposite sides of the cutoff.

\begin{figure}[ht]
\centering
\begin{minipage}[t]{0.21\linewidth}
\centering\small\textbf{(a) Wall layouts}\par\smallskip
\begin{tikzpicture}[x=0.84cm,y=0.84cm,font=\footnotesize]
  \foreach \xx/\yy/\lab/\coord in {0/0.90/Original/30,2.15/0.65/Moved/38}{
    \begin{scope}[shift={(\xx,0)}]
      \draw[black!45] (0,0) rectangle (1.65,1.65);
      \draw[ink,line width=2pt] (0.825,0)--(0.825,\yy-0.12)
        (0.825,\yy+0.12)--(0.825,1.65);
      \node at (0.825,-0.30) {\lab};
      \node at (0.825,-0.63) {$y=\coord$};
    \end{scope}
  }
\end{tikzpicture}
\end{minipage}\hfill
\begin{minipage}[t]{0.275\linewidth}
\centering\small\textbf{(b) Training pairs}\par\smallskip
\begin{tikzpicture}[x=0.69cm,y=0.82cm,font=\footnotesize]
  \node at (2.5,1.35) {Rank by predicted cost};
  \draw[black!55,dashed] (2.5,0.21)--(2.5,0.99);
  \foreach \xx/\rank in {0/8,1/9,2/10,3/11,4/12,5/13}{
    \node[draw=black!55,rounded corners=1pt,minimum width=0.51cm,
          minimum height=0.44cm,inner sep=0pt] at (\xx,0.60) {\rank};
  }
  \draw[ink,thick] (2,0.91)--(2,1.04)--(3,1.04)--(3,0.91);
  \draw[ink,thick] (0,0.29)--(0,0.16)--(1,0.16)--(1,0.29);
  \node at (2.5,-0.24) {10--11: crosses the cutoff};
  \node at (2.5,-0.70) {8--9: stays on one side};
\end{tikzpicture}
\end{minipage}\hfill
\begin{minipage}[t]{0.50\linewidth}
\centering\small\textbf{(c) Frontier ranking vs.\ controls}\par\smallskip
\begin{tikzpicture}[x=0.047cm,y=0.56cm,font=\footnotesize]
  \draw[black!55,dashed] (0,-0.2)--(0,2.38);
  \foreach \yy/\lab/\lo/\midpt/\hi in {2/Frozen model/23.125/39.375/55.625,1/Uniform ranking/-24.375/-6.875/9.375,0/Regression alone/-35.625/-21.25/-8.75}{
    \node[anchor=east] at (-41,\yy) {\lab};
    \draw[ink,line width=1pt] (\lo,\yy)--(\hi,\yy);
    \fill[ink] (\midpt,\yy) circle[radius=2.4pt];
  }
  \draw (-40,-0.65)--(60,-0.65);
  \foreach \xx in {-40,-20,0,20,40,60}{
    \draw (\xx,-0.65)--(\xx,-0.78) node[below] {$\xx$};
  }
  \node at (10,-1.90) {Success difference (percentage points)};
\end{tikzpicture}
\end{minipage}
\caption{(a) Only the doorway moves (not to scale). (b) Of 300 plans, six near the top-ten cutoff supply the training examples. Frontier ranking samples only eligible pairs that cross the cutoff, such as 10--11. Uniform ranking can sample that pair or a same-side pair such as 8--9. Regression alone uses the same trajectories without a ranking loss. (c) Adaptation success for frontier ranking minus success for each control on the same 32 confirmation tasks. Dots are mean paired differences across five schedules; lines are 95\% crossed bootstrap intervals. Values to the right of zero favor frontier ranking. The frozen model was evaluated once per task.}
\label{fig:wall-controls}
\end{figure}
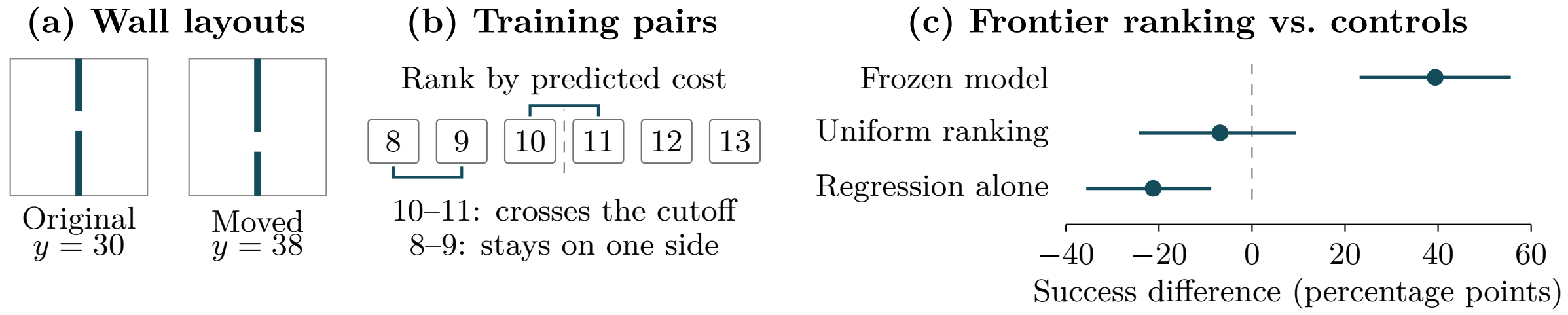

Moving the doorway lets us ask whether that extra training objective helps the agent navigate a changed layout and what it loses on the original one. Figure~\ref{fig:wall-controls}(c) compares success on the changed layout. Against the frozen predictor, the model trained with frontier ranking gained about 39 percentage points in success. That comparison credits the whole training procedure. To isolate the ranking term, we trained on the same data with the same update schedule and left out just that term. Regression alone then solved more tasks in each of the five confirmatory fits. A third comparison, with pairs sampled uniformly from the six plans nearest the cutoff, asks a narrower question: if we already train the model to rank pairs, does it matter which pairs we choose?

In Push-T, we studied a different use of elite plans: deciding where to spend search time without changing the model. If the retained plans agree on which actions to take for one task but disagree for another, the latter might benefit more from extra rounds. We gave one task six rounds and its partner two. Four rounds each tests whether this policy beats an equal split; a lottery with the same six/two split tests whether disagreement identifies the right task. Push-T was a development study. In both environments we judged each plan by where it took the agent in the simulator.

\section{Background and related work}
A visual world model can help a planner choose actions without predicting every pixel. PlaNet searches for action sequences using learned latent dynamics \cite{planet}; DINO-WM predicts pretrained visual features and searches for actions that bring those features close to a goal image \cite{dinowm}. Terver et al.\ compare the effects of predictor architecture, training objective and search algorithm on physical planning \cite{jepa}. We use their implementation and keep the goal cost and planner fixed in Wall so that the comparison turns on how the predictor was trained.

A good prediction score need not translate into good control. Lambert et al.\ study the mismatch between one-step likelihood and downstream task performance \cite{mismatch}. Farahmand et al.\ fit a transition model using a loss that depends on the value function \cite{vaml}; Grimm et al.\ ask when two models give the same Bellman updates for a specified set of functions and policies \cite{ve}. Our training target is narrower: which of two action sequences ends closer to the goal in the model's feature space? Even a correct ordering on the training pairs need not help the next search find a plan that succeeds.

Two recent approaches use the ordering of candidate actions in different ways. AD-WM trains an action-discriminative predictor and reports a closer association between elite regret and planning success than between whole-bank ranking and success \cite{adwm}. Lu et al.\ identify the part of prediction error that can reverse a pair's ordering, then combine scores from multiple checkpoints to select a plan \cite{das}. We instead evaluate a single predictor at a time. Our comparison tests whether adding a ranking loss to regression helps on executed plans, and whether choosing pairs across the elite cutoff matters once that loss is present.

Search itself can also fail: a planner cannot choose a good action sequence if it never samples one. Jia et al.\ distinguish this case from misranking a good candidate in the sampled set \cite{searchscore}. In the cross-entropy method (CEM), selected candidates guide the next sampling distribution \cite{cem}; PETS uses CEM to optimize actions under learned probabilistic dynamics \cite{pets}. Pinneri et al.\ make CEM more sample-efficient through temporally correlated proposals and memory \cite{icem}. Scope-WM reuses promising sequences to reduce later search budgets \cite{scope}. Our Push-T study leaves the sampler unchanged. It tests a decision across tasks: with eight rounds to share, does disagreement among the elite plans identify which task should get six?

\section{Wall: learning from the selection boundary}
\paragraph{Task and endpoint.} An agent navigates a wall with a doorway. The wall coordinate is 32 in both layouts; the doorway coordinate is 38 in the adaptation layout and 30 in the retention layout. Each evaluation consists of a start--goal pair, a 30-round CEM search and a rollout of its 30 actions. Each round samples 300 candidates and retains ten elites. Success means final physical distance to goal below 4.5 simulator units. Success is not an input to the planner.

\paragraph{Training data.} Starting from a common reference predictor $B$, we generate one initial candidate population per training task. Before observing outcomes, we retain six plans, ranked 8 through 13 by predicted cost. We execute all six from the same state and encode their observed endpoints. The label $y_i$ is the native goal cost evaluated with the observed endpoint of plan $i$, not a binary success label. We require at least three distinguishable cross-cutoff pairs in a bank; an inversion is not required. Fourteen of the 16 designated banks are eligible; the others are not replaced.

\paragraph{Matched fits.} Regression ($R$) predicts six successive latent steps from the initial observation, feeding its own predictions back as inputs. Each update uses all six trajectories from one bank and six replay clips. Two further fits add a pairwise logistic ranking term of the form used in RankNet \cite{ranknet} to the same regression loss. For predicted terminal costs $c_i$ and three pairs sampled without replacement, this term is
\[
  \frac{0.1}{3}\sum_{(i,j)}
     \log\!\left(1+\exp[-\operatorname{sign}(y_i-y_j)(c_i-c_j)]\right).
\]
Uniform ranking ($U$) samples from all eligible pairs of the six plans, not from the entire population of 300. Frontier ranking ($F$) pairs a plan ranked 8--10 with one ranked 11--13, as shown in Figure~\ref{fig:wall-controls}(b). Both exclude differences at or below $10^{-6}+10^{-4}\max(|y_i|,|y_j|)$. Within each training seed, all fits start from $B$ and use the same 200-update bank and replay schedule, training the predictor with AdamW (learning rate $5\times10^{-5}$, zero weight decay). The update counts are matched; the training times need not be.

\subsection{Pilot: one fitted predictor per condition}
\paragraph{Evaluation and decision rule.} All four predictors face the same 32 fresh tasks per layout with the same planner seed for each task. Five execution blocks ran on V100 GPUs and three on RTX A6000 GPUs; the four predictors for any one task ran on the same hardware. All 256 task--model cells were accounted for. Before evaluation, we required $F$ to solve at least four more adaptation tasks than \emph{each} trained control and lose at most two tasks that $B$ solved on retention. The last criterion counts gross losses: gaining a different task does not erase one.

\begin{table}[ht]
\centering
\caption{Wall pilot: tasks solved after 30 actions. Each column uses the same 32 tasks for all four predictors.}
\label{tab:wall}
\begin{tabular}{@{}lrr@{}}\toprule
Predictor & Adaptation (/32) & Retention (/32) \\ \midrule
Frozen reference ($B$) & 4 & 26 \\
Regression ($R$) & 23 & 25 \\
Regression + uniform ranking ($U$) & 16 & 19 \\
Regression + frontier ranking ($F$) & 24 & 19 \\ \bottomrule
\end{tabular}
\end{table}

On the pilot adaptation layout, $F$ solved nine tasks that $U$ missed and missed one that $U$ solved (Table~\ref{tab:wall}). The net gain was 25.0 percentage points (95\% paired task-bootstrap interval 9.4 to 43.8). Against $R$, $F$ gained three tasks and lost two: 3.1 points ($-9.4$ to 15.6). The percentile intervals use 50,000 paired task resamples within layout. They describe variation across tasks for these fitted predictors. They do not measure variation across independent fits or establish equivalence with regression.

On retention, $F$ missed eight of the 26 tasks that $B$ solved and gained one of the six that $B$ missed. Regression alone solved 25 retention tasks and came within one success of $F$ on adaptation. Frontier ranking cleared the adaptation margin against uniform ranking, but missed the margin against regression and exceeded the retention loss limit.

\subsection{Confirmation: new tasks and five training schedules}
The pilot left open whether its advantage over uniform sampling would survive a change of training schedule and evaluation tasks. Before evaluating the new panel, we fixed five schedule seeds (1612101--1612105), 32 new start--goal pairs per layout, the weights to evaluate, and a joint decision rule. Each schedule varies the sequence of banks, replay clips and sampled pairs. Within a seed, the three fits share the bank and replay sequence. The starting checkpoint and 14 training banks are unchanged: this test varies neither the training corpus nor the pretrained model.

We evaluated the final predictor from each fit, plus $B$ once per task: 64 tasks $\times$ 16 predictors. All predictors for a task used the same planning seed and hardware. Twelve blocks ran on V100 GPUs and four on RTX A6000 GPUs, with two adaptation and two retention tasks per block. We checked every cell against the task and weight manifest and recomputed success from the last of the 30 executed actions. No pilot task entered this panel.

A schedule passed only if $F$ solved at least four more adaptation tasks than both $R$ and $U$ separately and lost at most two retention tasks that $B$ solved. At least four of the five schedules had to pass. This was a practical threshold specified before evaluation, not a significance test. We report paired differences and percentile intervals from 50,000 crossed bootstrap draws (seed 161118), following the row-and-column resampling scheme of Owen \cite{owen}: resample schedules and tasks with replacement, keeping methods paired and tasks within layout. The 1,024 cells are not independent trials.

\begin{table}[ht]
\centering\small
\caption{Wall confirmation. Counts out of 32 tasks per layout; $F$, $R$, $U$ denote frontier ranking, regression alone and uniform ranking. Losses count tasks solved by $B$ but missed by $F$, regardless of gains elsewhere. $B$ solved 2 adaptation and 26 retention tasks.}
\label{tab:confirm}
\begin{tabular}{@{}lrrrrrrr@{}}\toprule
&\multicolumn{3}{c}{Adaptation: solved}&\multicolumn{3}{c}{Retention: solved}&Retention\\
\cmidrule(lr){2-4}\cmidrule(lr){5-7}
Schedule seed & $F$ & $R$ & $U$ & $F$ & $R$ & $U$ & losses \\\midrule
1612101 & 15 & 22 & 18 & 22 & 23 & 19 & 5 \\
1612102 &  8 & 20 & 17 & 24 & 28 & 21 & 4 \\
1612103 & 18 & 24 & 18 & 24 & 25 & 21 & 4 \\
1612104 & 17 & 20 & 12 & 22 & 25 & 25 & 5 \\
1612105 & 15 & 21 & 19 & 24 & 22 & 23 & 4 \\\bottomrule
\end{tabular}
\end{table}

Regression solved more adaptation tasks than frontier ranking in all five schedules (Table~\ref{tab:confirm}). The net differences for $F-R$ were $-7,-12,-6,-3,-6$ tasks. Averaged over schedules, the difference was $-21.25$ percentage points (95\% interval $[-35.63,-8.75]$). Against uniform ranking the difference was $-6.88$ points ($[-24.38,9.38]$); only seed 1612104 cleared the four-task margin against that control. The pilot advantage over uniform ranking did not recur on average, and the interval admits differences in either direction.

Frontier ranking lost four or five of the frozen predictor's 26 retention successes under every schedule. None of the five schedules met the joint criterion. Compared with the frozen predictor, frontier ranking raised mean adaptation success by 39.38 points. Regression alone gained more, so the comparison with the frozen predictor cannot credit the ranking term for the improvement.

\section{Push-T development study: allocating a fixed search budget}
\paragraph{Task and motivating observations.} In the Push-T benchmark of Chi et al.\ \cite{pusht}, the task requires moving an agent and a T-shaped block to a target configuration. The predictor stays frozen. A plan contains six groups of five planar actions. Success requires both a joint Euclidean error below 20 pixels across the four agent and block position coordinates and a wrapped block-angle error below $\pi/9$. These endpoint criteria are distinct from the visual and proprioceptive cost minimized by CEM. Physical execution here and in Wall refers to simulator state, not a real-robot trial.

On six high-rotation development tasks, we executed all ten elites. Of the 60 candidate rollouts in each round, 5 reached the goal in round one and 23 in round two. The action-wise mean of the round-two elites succeeded on all six tasks; the top-ranked candidate succeeded on five. The same six tasks supplied all these observations. On eight other tasks, stopping after two rounds instead of 30 cut mean search time from 149.9 to 10.0 seconds, but successes fell from eight to seven. We used these observations to design a rule for sharing a fixed search budget between tasks.

\paragraph{Allocation rule.} We pair two tasks in the same rotation stratum and run two CEM rounds on each. For each task let $s_d$ be the sample standard deviation of its ten elite plans in normalized action coordinate $d$. The dispersion score is
\[
  D=\left(\tfrac{1}{60}\sum_{d=1}^{60}s_d^2\right)^{1/2}.
\]
We give four more rounds to the task with larger $D$. If the scores tie exactly, the task with the smaller seed stops. Each task returns the mean plan of its final ten elites. The rule uses no fitted threshold and has no access to outcomes or physical errors when assigning rounds. It allocates a shared budget to a \emph{pair}; it does not decide when to stop an isolated task.

\paragraph{Controls and sampling.} Fixed allocation gives four rounds to each task. A blind lottery uses the same two/six split as the dispersion rule but assigns the six rounds by a fair draw. The follow-up uses 12 same-stratum pairs from a new seed range: the first 12 eligible low-rotation tasks ($\leq10^\circ$) and 12 high-rotation tasks ($>20^\circ$), selected in seed order without planner outcomes. Demonstrations must displace the block at least 20 pixels and yield distinct trajectories and nontrivial goals. Within each stratum, adjacent eligible seeds are paired. One precomputed draw per pair (PCG64, seed 682941) determines the lottery allocation. Policies share model weights and task-specific candidate-noise prefixes; each receives 96 rounds. Timing order rotates through the six policy permutations twice. Synchronized search time excludes common encoding and physical execution.

\begin{table}[ht]
\centering
\caption{Push-T: tasks solved and mean synchronized search time in the fresh development follow-up. Every allocation uses eight rounds per pair.}
\label{tab:push}
\begin{tabular}{@{}lrrrr@{}}\toprule
Allocation & Low (/12) & High (/12) & All (/24) & s/task \\ \midrule
Dispersion: 2 and 6 & 11 & 9 & 20 & 20.031 \\
Fixed: 4 each & 10 & 12 & 22 & 20.033 \\
Lottery: 2 and 6 & 11 & 10 & 21 & 20.035 \\ \bottomrule
\end{tabular}
\end{table}

\paragraph{Pilot versus follow-up.} On an earlier 16-task development panel, dispersion solved all 16 tasks and fixed allocation solved 15. One discordant task accounted for that advantage; the pilot did not include the lottery. We froze the rule and required more successes than \emph{both} controls on the new tasks, with mean search time within 5\% of each. Table~\ref{tab:push} shows that timing met the tolerance and success did not. Against fixed allocation, dispersion gained two tasks and lost four; against the lottery, it gained one and lost two. The two unequal policies made different assignments in eight of twelve pairs.

All three high-rotation tasks that succeeded under fixed allocation but failed under dispersion received only two rounds under dispersion. The lottery gave six rounds to two of them, and both succeeded. The third received two rounds under the lottery as well, so we do not know whether six would have helped. Dispersion missed the development criterion. The separate Push-T evaluation panel remained unopened.

\section{Discussion and limitations}
In the Wall pilot, choosing pairs at the cutoff helped relative to uniform sampling when both predictors used a ranking loss. On new tasks with five new schedules, the interval for that comparison included gains and losses. Regression alone had higher mean adaptation success. We compared objectives at one loss weight using one procedure for building training banks. The experiment does not explain why the ranking term hurt adaptation here or establish that pairwise supervision generally does so.

In Push-T, the lottery asked whether dispersion could identify \emph{which} task should get more rounds, beyond any benefit from unequal search depth. The one-task advantage over equal allocation in the pilot did not recur on new tasks, and dispersion also trailed the lottery. Four rounds per task remains a useful reference here; we did not test which fixed depth is best.

Wall covers two layouts, a shared pretrained predictor and training corpus, and one planner seed per task. Five training schedules expose variation hidden by the single-fit pilot, but give limited precision about other fits. Hardware was matched within tasks but not crossed across blocks; these data do not estimate hardware effects. Push-T covers development tasks with demonstration-derived goals, one frozen model, one dispersion rule and one realization of the lottery. Tasks in a pair share a budget; candidate plans and individual rounds are not independent replicates. There is no pooled success rate across environments, no fitted Push-T frontier model and no comparison establishing state-of-the-art superiority.

\section{Conclusion}
On Wall adaptation tasks, frontier ranking solved one more task than regression in the pilot and fewer than regression in every confirmatory fit. In the separate Push-T development comparison, giving more rounds to the task with greater elite dispersion solved fewer tasks than either an equal split or a blind lottery. For these settings, comparisons with regression alone and equal allocation are necessary before crediting the elite information for a gain.

\paragraph{Data and code availability.} The derived outcomes and analysis scripts are available in the accompanying supplement and in the \href{https://github.com/acandreani/elite-plans-matched-controls/releases/tag/v1.0}{public GitHub repository (release v1.0)}. The Wall data include task identifiers, hardware groups and terminal outcomes, with the 1,024 confirmatory records kept separate from the pilot. The Push-T data include search allocations and final position and angle errors. The scripts reproduce the paired counts and confirmatory intervals from these records without a GPU; they do not rerun training or planning.

\section*{Acknowledgments}
The author thanks the National Laboratory for Scientific Computing (LNCC/MCTI, Brazil) for access to the \href{https://sdumont.lncc.br/}{Santos Dumont (SDumont) supercomputer}, used for model training and evaluation in the Wall experiments.

\end{document}